\pdfoutput=1
\documentclass[conference]{IEEEtran}
\usepackage{times}
\usepackage{booktabs}
\usepackage{xcolor}
\usepackage{graphicx}
\usepackage{multirow}

\usepackage[numbers,sort]{natbib}
\usepackage{multicol}
\usepackage[bookmarks=true]{hyperref}
\usepackage{amssymb}
\usepackage{amsmath}
\usepackage{pifont}

\newcommand{\methodname}{SLING}

\begin{document}

% paper title
\title{Integrating Symbolic and World Model Planning \\via Learned Abstraction and Concretization}

\author{
  \authorblockN{Sungjin Park, Woojin Lee, Junho Lee$^\dagger$, and Changjoo Nam$^\dagger$}
  \authorblockA{Sogang University, South Korea\\
  \texttt{\{sungjin.park, woojin2002, junho.lee, cjnam\}@sogang.ac.kr}\\
  $^\dagger$Corresponding authors}
}

% avoiding spaces at the end of the author lines is not a problem with
% conference papers because we don't use \thanks or \IEEEmembership

% \bstctlcite{IEEEexample:BSTcontrol}
\maketitle

\begin{abstract}

We propose a planning framework for multi-stage robotic manipulation using latent world models.
We consider tasks in which some operations must be performed before others can succeed.
Solving such tasks requires both task planning (i.e., which operations to perform and in what order) and continuous action planning (i.e., how to execute each operation).
Existing world model planners either plan directly toward the goal observation or decompose tasks into shorter-horizon or object-centric subproblems.
In both cases, the planner does not explicitly consider what each operation requires and achieves.
Symbolic planning represents these as the preconditions and effects of operations and orders operations accordingly.
However, symbolic planning alone cannot determine continuous actions and requires symbolic states that are not directly available from observations.
Our framework \methodname{} connects symbolic planning with a frozen latent world model through two learned mappings.
Abstraction maps latent representations of observations to symbolic states for task planning.
Concretization maps each planned operation to a latent subgoal for continuous action planning.
During execution, \methodname{} updates the symbolic state from observations to monitor each operation and replan when necessary.
On OGBench Scene and Cube-Triple, compared with using the frozen latent world model alone, \methodname{} raises the success rates from 3.7\% to 57.8\% and from 3.3\% to 65.2\%, respectively.
\methodname{} also outperforms other world model planners by more than 20 percentage points in overall success rate on both benchmarks.

\end{abstract}

\IEEEpeerreviewmaketitle

% ===================================================================== %

\section{Introduction}

\begin{figure}[!t]
    \centering
    \includegraphics[width=\columnwidth]{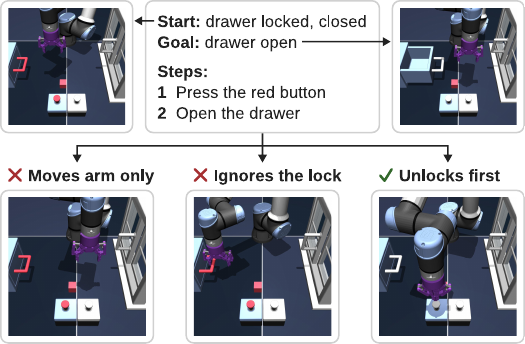}
    \caption{
    An example of a multi-stage manipulation task.
    The locked drawer can be opened only after the red button is pressed.
    Since unlocking reduces the latent distance to the goal observation only slightly, planning toward it can move only the arm (left) or pull the locked drawer (middle).
    With a task plan, the robot instead unlocks the drawer first (right).
    }
    \label{fig:teaser}
    \vspace{-15pt}
\end{figure}

% P1: Background and problem setting
Latent world models~\cite{zhou2025dinowm, assran2025vjepa2, maes2026lewm} have emerged as a promising approach to planning from visual observations in robotic manipulation.
These models predict future latent states, enabling planners to search for continuous action sequences that minimize the distance between predicted and goal latent states. 
They have performed well on short-horizon tasks such as reaching and pushing.
In multi-stage manipulation, however, an operation can often succeed only after another operation has been performed.
For example, as shown in Fig.~\ref{fig:teaser}, a locked drawer must be unlocked before it can be opened.
Solving such tasks requires both task planning to select and order operations and continuous action planning to execute each operation.

% P2: Existing approaches and limitations
Latent world model planners struggle with multi-stage manipulation when they plan directly over continuous actions (i.e., flat planning). 
A single long action sequence must then cover all operations and implicitly determine their order, which enlarges the search space and accumulates prediction errors~\cite{zhang2026hwm,zhang2026hjepa}.
Moreover, world models built on patch-level features tend to focus on the robot and background rather than small objects~\cite{goswami2026worlddp}, so the distance to the goal latent state reflects changes in object states only weakly.
This distance can also trap the planner in local minima when a task requires temporarily moving away from the goal~\cite{zhang2026hwm}.
Hierarchical approaches alleviate these difficulties by decomposing tasks into shorter-horizon~\cite{zhang2026hwm, zhang2026hjepa} or object-centric~\cite{goswami2026worlddp} subgoals.
However, decomposition alone does not consider what each operation requires and achieves.
These approaches can still select a subgoal whose required conditions are not yet satisfied (e.g., pulling the drawer before unlocking it, as in Fig.~\ref{fig:teaser}).

% ===================================================================== %
% ===================================================================== %

% P3: Motivation
Symbolic planning explicitly represents what decomposition lacks: the preconditions and effects of operations.
Using them, a symbolic planner orders operations so that earlier effects satisfy later preconditions.
However, symbolic planning does not produce continuous actions. 
Latent world models can complement it by planning continuous actions for each short-horizon operation.
Combining the two requires connecting their different state representations in both directions. 
In one direction, task planning requires symbolic states, which are not directly available from observations. 
In the other direction, continuous action planning requires a target latent state for each operation, which its symbolic effects do not determine.

% P4: Proposed framework
We hypothesize that \emph{a frozen latent world model can solve multi-stage manipulation tasks by planning toward latent subgoals derived from a symbolic plan.}
To test this hypothesis, we propose \textbf{S}ymbolic-\textbf{L}atent \textbf{IN}te\textbf{G}ration (\methodname{}), which connects the symbolic planner and the world model through learned abstraction and concretization.
An \textit{abstractor} maps the current and goal latent states to symbolic states, from which the symbolic planner constructs a task plan.
For each planned operation, a \textit{concretizer} generates a latent subgoal that satisfies its effects, and the world model planner searches for continuous actions toward this subgoal.
Thus, the world model planner only needs to reach short-horizon subgoals, and the task plan ensures that each operation starts with its preconditions satisfied. 
During execution, the abstractor checks whether the effects have been achieved and whether the conditions required throughout the operation still hold (execution monitoring).
When the effects are achieved or such a condition is violated, the symbolic planner recomputes the task plan from the updated symbolic state (symbolic replanning).
Both modules are trained on an offline dataset while the world model remains frozen, so \methodname{} can be added to an existing world model without retraining it.

% P5: Contributions
Our main contributions are summarized as follows:
\begin{itemize}
    \item
    We propose \methodname{}, a framework that integrates symbolic planning with a latent world model for multi-stage manipulation while keeping the world model frozen.
    \item
    We connect the two planners through an abstractor, which maps latent states to symbolic states, and a concretizer, which generates a latent subgoal for each planned operation.
    During execution, \methodname{} performs execution monitoring and symbolic replanning from observations.
    \item
    We show that, with the same frozen world model, integrating symbolic planning raises the success rate from 3.7\% to 57.8\% on OGBench Scene and from 3.3\% to 65.2\% on Cube-Triple, and that \methodname{} outperforms flat and hierarchical world model baselines.
\end{itemize}
% ===================================================================== %

\section{Related Work}
\label{sec:related}

% P1: Task planning with world model
Recent work extends latent world model planning to long-horizon, multi-stage tasks through hierarchical decomposition.
HWM~\cite{zhang2026hwm} and H-JEPA~\cite{zhang2026hjepa} learn world models at multiple timescales and use high-level predictions as subgoals for low-level planning.
WorldDP~\cite{goswami2026worlddp} plans subgoals for each object based on object-centric goal distances and uses a diffusion policy to reach them.
LAGO~\cite{barbeau2026lago} predicts latent subgoals from language instructions in the latent space of the world model.
However, these approaches generate subgoals temporally, by object in a predefined order, or from language, without explicitly considering what each operation requires and achieves.

% P2: Continuous action planning with symbolic planner
Several learning-based task and motion planning approaches use symbolic planning to select and order operations.
In~\cite{silver2022neurosymbolic}, neuro-symbolic skills consisting of symbolic operators, subgoal samplers, and subgoal-conditioned policies are learned for bilevel planning.
\mbox{H-WM}~\cite{huang2026hwm} uses a learned logical world model to generate symbolic plans and a visual world model to predict latent subgoals that guide vision-language-action policies.
STRIPS-WM~\cite{ajith2026stripswm} learns STRIPS-style predicates and operators from images and executes each planned operation with a predefined high-level primitive.
These approaches rely on learned policies or predefined high-level primitives to execute the planned operations.

% 우리의 차이점
Unlike hierarchical world model planners, \methodname{} uses symbolic planning to select and order operations based on their preconditions and effects.
Instead of learned policies or predefined high-level primitives, \methodname{} plans continuous actions toward latent subgoals with a pretrained world model.

% ===================================================================== %

\begin{figure*}[t]
    \centering
    \includegraphics[width=\textwidth]{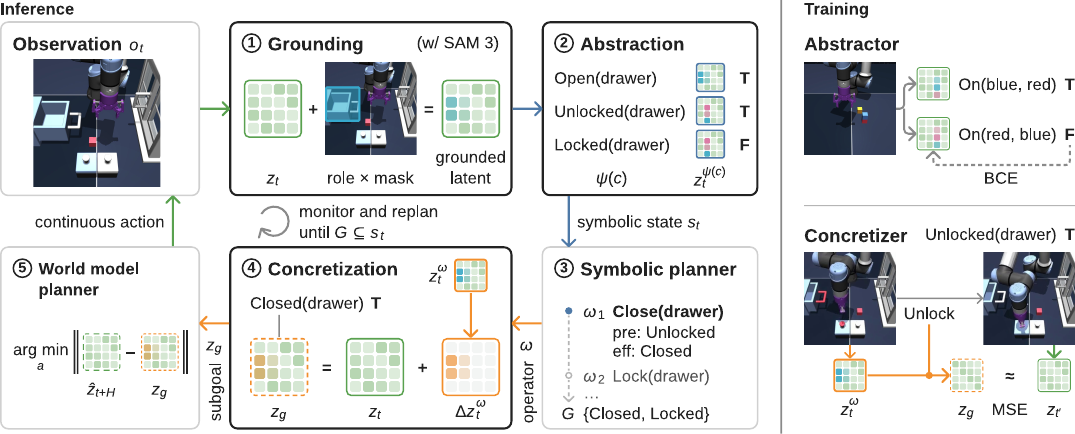}
    \caption{
    \methodname{} connects symbolic planning with a frozen latent world model.
    Left: \ding{172} Grounding adds role embeddings to the patches of $z_t$ covered by object masks.
    \ding{173} Abstraction predicts whether each ground atom holds to form the symbolic state $s_t$.
    \ding{174} The symbolic planner finds a task plan to the symbolic goal $G$.
    \ding{175} Concretization maps the current ground operator $\omega$ to a latent subgoal $z_g$ in which its effects hold.
    \ding{176} The world model planner finds continuous actions toward $z_g$.
    As the robot executes them, $s_t$ is updated from new observations, and the task plan is recomputed until $G \subseteq s_t$.
    Right: The abstractor is trained with a BCE loss on ground atom labels, and the concretizer with an MSE loss to a target latent state $z_{t'}$ in which the effects hold.
    }
    \label{fig:overview}
    \vspace{-10pt}
\end{figure*}

% ===================================================================== %

\section{Problem Formulation}

\subsection{Preliminaries}

\subsubsection{Latent World Model Planning}

% P1: Latent world model
Following~\cite{zhou2025dinowm, assran2025vjepa2, terver2026jepawm}, a latent world model consists of a visual encoder $E$ and an action-conditioned predictor $P$.
The encoder maps an observation $o_t$ to a latent state $z_t = E(o_t) = \{z_{t,i}\}_{i=1}^{N}$, where $z_{t,i} \in \mathbb{R}^{D}$ is the token of the $i$-th image patch.
The predictor outputs the next latent state $\hat{z}_{t+1} = P(z_t, a_t)$ from the current latent state $z_t$ and an action $a_t$.

% P2: Continuous action planning
Given the current latent state $z_t$ and a latent target $z_g$, the world model planner evaluates candidate action sequences over a planning horizon $H$.
For each candidate action sequence $a_{t:t+H-1}$, the predictor is rolled out autoregressively from $\hat{z}_t = z_t$.
The planner minimizes the squared distance between the predicted terminal latent state $\hat{z}_{t+H}$ and $z_g$:
\begin{equation}
    a_{t:t+H-1}^{*}
    =
    \operatorname*{arg\,min}_{a_{t:t+H-1}}
    \big\| z_g - \hat{z}_{t+H} \big\|_2^2 .
    \label{eq:wm_planning}
\end{equation}
Equation~\eqref{eq:wm_planning} is typically solved with a sampling-based optimizer such as the cross-entropy method~\cite{rubinstein1999cem} and applied in a receding-horizon manner as in model predictive control.
In goal-conditioned visual planning, the latent target is the encoded goal observation, $z_g = E(o_g)$.

\subsubsection{Symbolic Planning}

% P1: Symbolic state representation
Symbolic planning represents the environment with predicates that describe properties of and relations between objects.
Let $\Psi$ be a set of predicates over a finite set of objects, where each $\psi \in \Psi$ takes $\ell \geq 0$ arguments.
A ground atom $\psi(c)$ is obtained by binding the arguments of $\psi$ to a tuple of objects $c = (c_1, \ldots, c_\ell)$.
Let $\mathcal{F}$ denote the set of all ground atoms.
A symbolic state $s \subseteq \mathcal{F}$ is the set of ground atoms that hold.

% P2: Symbolic operators and transitions
Operators define transitions between symbolic states. 
An operator is defined over object variables, with preconditions and effects expressed as atoms over these variables.
Binding its variables to objects yields a ground operator $\omega$.
Let $\Omega$ denote the set of all ground operators. 
Each ground operator $\omega$ specifies four sets of ground atoms: preconditions $\mathrm{Pre}(\omega)$, add effects $\mathrm{Eff}^{+}(\omega)$, delete effects $\mathrm{Eff}^{-}(\omega)$, and invariant conditions $\mathrm{Inv}(\omega)$. 
A ground operator $\omega$ is applicable in a symbolic state $s$ if $\mathrm{Pre}(\omega) \subseteq s$, and applying $\omega$ yields the successor state
\begin{equation}
    s' = (s \setminus \mathrm{Eff}^{-}(\omega)) \cup \mathrm{Eff}^{+}(\omega).
    \label{eq:symbolic_transition}
\end{equation}
The invariant conditions must hold throughout the execution of $\omega$~\cite{fox2003pddl21}.

% P3: Symbolic planning
A symbolic goal $G \subseteq \mathcal{F}$ is a set of ground atoms, and a symbolic state $s$ satisfies $G$ if $G \subseteq s$.
Given a symbolic state $s$ and a goal $G$, a symbolic planner searches for a task plan $\pi = (\omega_1, \ldots, \omega_K)$ with $\omega_k \in \Omega$.
The plan is valid if each $\omega_k$ is applicable in the state reached from $s$ by Eq.~\eqref{eq:symbolic_transition}, and the final state satisfies $G$.

\subsection{Problem Definition}

% P1: Problem
We consider long-horizon, multi-stage manipulation tasks in which the robot receives a visual observation $o_t$ and takes a continuous action $a_t$ at each time step $t$.
Let $\Psi_G \subseteq \Psi$ denote the designated goal predicates.
The symbolic goal $G$ is the set of their ground atoms that hold in the state represented by a goal observation $o_g$.
The objective is to find a continuous action sequence that reaches a state satisfying $G$.
At inference time, the robot observes $o_t$ and $o_g$, while the symbolic state $s_t$, the goal $G$, and the task plan $\pi$ are not given.

% P2: Assumption
For each environment, we are given an offline dataset of observations and actions, together with recorded robot states, object states, and object masks.
For symbolic planning, we assume a predefined symbolic domain consisting of predicates $\Psi$, including goal predicates $\Psi_G$, and ground operators $\Omega$ over a known set of objects.
For continuous action planning, we use a latent world model pretrained on the observations and actions in this dataset.

% ===================================================================== %

\section{Method}

% Overview
\methodname{} (Fig.~\ref{fig:overview}) connects a symbolic planner and a world model planner through two modules: an abstractor and a concretizer.
Both modules operate on a grounded latent representation that incorporates object information into latent states.

\subsection{Grounded Latent Representation}
\label{sec:grounded}

% P1: Motivation
A latent state encodes the entire observation as a set of patch tokens.
In contrast, each ground atom in a symbolic state refers to specific objects, and each object plays a distinct role.
For example, in $\mathrm{On}(c_1, c_2)$, the first argument is the object placed on top, and the second is the supporting object.
Thus, for the same latent state, $\mathrm{On}(\texttt{red\_cube},\texttt{blue\_cube})$ may hold while $\mathrm{On}(\texttt{blue\_cube},\texttt{red\_cube})$ does not.
To map between latent and symbolic states, we therefore need to indicate which patch tokens belong to each object and which role each object plays.

% P2: Construction of grounded latent representations
To encode this information, we construct a grounded latent representation $z^{\psi(c)}_t$ for each ground atom $\psi(c)$.
For the $j$-th object of $\psi(c)$, we obtain its object mask in the current or goal observation and compute the fraction $m^{(j)}_{t,i}$ of image patch $i$ covered by the mask.
To distinguish the roles of the objects, we add a learnable role embedding $e^{(j)}$ for the $j$-th argument, shared across all ground atoms.
Each patch token is augmented with the role embeddings weighted by the mask coverage:
\begin{equation}
    z^{\psi(c)}_t = \{z^{\psi(c)}_{t,i}\}_{i=1}^{N},
    \qquad
    z^{\psi(c)}_{t,i} = z_{t,i} + \sum_j m^{(j)}_{t,i} e^{(j)}.
\end{equation}
For each ground operator $\omega$, we construct $z^{\omega}_t$ in the same way from the objects of $\omega$.
During training, we use the recorded object masks, and at inference time, we predict them with SAM~3~\cite{carion2026sam3} prompted by object names.

% P3: Properties of the grounded latent representation
Even from the same latent state, the grounded latent representation differs across ground atoms according to their objects and roles.
For example, $\mathrm{Holding}(\texttt{red\_cube})$ and $\mathrm{Holding}(\texttt{blue\_cube})$ have the same predicate but yield different representations.
The abstractor and the concretizer take $z^{\psi(c)}_t$ and $z^{\omega}_t$ as input, respectively, so they can be applied to different objects by changing only the object masks.

\subsection{Latent-to-Symbolic Abstraction}
\label{sec:abstraction}

% P1: Predicate evaluation and symbolic state estimation
Abstraction maps a latent state to a symbolic state for symbolic task planning.
The abstractor $\alpha_\theta$ evaluates each ground atom $\psi(c)$ from two inputs: the grounded latent representation $z^{\psi(c)}_t$, which specifies the objects, and a learnable predicate query, which specifies the predicate $\psi$.
The abstractor is a transformer in which the predicate query attends to the grounded patch tokens to output the probability $\alpha_\theta(z^{\psi(c)}_t, \psi) \in [0, 1]$ that $\psi(c)$ holds.
Each ground atom is classified as True or False by the threshold $\tau_{\psi}$ of its predicate $\psi$.
The symbolic state is the set of ground atoms predicted to be True:
\begin{equation}
    s_t = \big\{\, \psi(c) \in \mathcal{F} : \alpha_\theta(z^{\psi(c)}_t, \psi) \geq \tau_{\psi} \,\big\}.
\end{equation}
The symbolic goal $G$ is obtained in the same way from the goal observation $o_g$, using only the ground atoms of $\Psi_G$.

% P2: Training
To train the abstractor, we sample observations from the offline dataset and construct $z^{\psi(c)}_t$ for each ground atom $\psi(c)$.
Each sample is labeled from the recorded states with whether $\psi(c)$ holds.
The abstractor is trained to predict these labels by minimizing the binary cross-entropy loss.
After training, $\tau_\psi$ is set for each predicate to the value that maximizes the F1 score on validation data.

\subsection{Symbolic-to-Latent Concretization}
\label{sec:concretization}

% P1: State-dependent concretization
Concretization maps a ground operator to a latent state in which its effects hold.
This latent state is used as a latent subgoal for continuous action planning.
Since many latent states satisfy the same effects, we choose the latent subgoal based on the current state.
For example, the latent subgoal for $\mathrm{Approach}(\texttt{red\_cube})$ varies with the current position of the red cube.

% P2: Latent subgoal generation
The concretizer $\gamma_\phi$ generates a latent subgoal for each ground operator $\omega$ from two inputs: the grounded latent representation $z^{\omega}_t$, which specifies the objects, and a learnable operator embedding, which specifies the operator regardless of the objects.
The concretizer is a transformer that outputs the latent subgoal by adding a predicted residual $\Delta z^{\omega}_{t,i}$ to each current patch token $z_{t,i}$:
\begin{equation}
    z_g = \gamma_\phi(z^{\omega}_t, \omega) = \{\, z_{t,i} + \Delta z^{\omega}_{t,i} \,\}_{i=1}^{N}.
\end{equation}
This residual formulation preserves the current visual context while capturing the changes required to achieve the effects of the ground operator $\omega$. 

% P3: Training
To train the concretizer, we first identify interaction intervals from the recorded states and actions, each corresponding to the execution of a ground operator.
Within each interval, we select a target time step $t'$ at which the effects of the ground operator hold (e.g., for $\mathrm{Unlock}(\texttt{drawer})$, the time step at which the drawer becomes unlocked).
We pair it with observations sampled at earlier times $t < t'$ in the same interval.
We train the concretizer by minimizing the mean squared error between its output $z_g$ and the latent state $z_{t'} = E(o_{t'})$.
Since $z_{t'}$ is produced by the encoder of the world model, the predicted $z_g$ is used directly as the latent target in Eq.~\eqref{eq:wm_planning}.

\subsection{Integrated Symbolic and World Model Planning}
\label{sec:integrated}

% P1: Symbolic task planning
At inference time, \methodname{} alternates between symbolic task planning and continuous action planning while monitoring execution to update the task plan.
The abstractor estimates the current symbolic state $s_t$ and the symbolic goal $G$.
Given $s_t$ and $G$, the symbolic planner uses breadth-first search to find a valid task plan $\pi = (\omega_1, \ldots, \omega_K)$.
The first ground operator $\omega_1$ is then selected for execution.

% P2: Operator execution
To execute $\omega_1$, the concretizer generates a latent subgoal $z_g$ conditioned on the current latent state.
Continuous action planning is then performed by solving Eq.~\eqref{eq:wm_planning}.
Opening and closing the gripper, which involve no arm motion, are instead executed with predefined commands.
These commands are represented as separate operators so that the symbolic planner can determine when to execute them based on their preconditions.

% P3: Execution monitoring and symbolic replanning
While $\omega_1$ is being executed, the abstractor checks whether $\mathrm{Eff}^{+}(\omega_1) \subseteq s_t$ or $\mathrm{Inv}(\omega_1) \not \subseteq s_t$ (execution monitoring).
In either case, we update the symbolic state and recompute the task plan (symbolic replanning).
Otherwise, execution of the current operator continues, while the concretizer periodically regenerates the latent subgoal from the current latent state to account for state changes.
This process repeats until the symbolic state $s_t$ satisfies the symbolic goal $G$.

% ===================================================================== %

\section{Experiments}

% Overview
To test our hypothesis, we evaluate \methodname{} on long-horizon, multi-stage manipulation tasks and address the following research questions:
\begin{itemize}
    \item[\textbf{Q1.}] Does integrating symbolic planning enable a frozen latent world model to solve multi-stage manipulation tasks?
    \item[\textbf{Q2.}] How does each component of \methodname{} contribute to task success?
    \item[\textbf{Q3.}] How does \methodname{} compare with existing flat and hierarchical world model planners?
\end{itemize}

\subsection{Experimental Setup}

% P1: Tasks and datasets
\subsubsection{Tasks and Datasets}
We evaluate \methodname{} in two OGBench manipulation environments~\cite{park2025ogbench}.
Scene contains a cube, a drawer, a sliding window, and two buttons that toggle the locks of the drawer and window.
Cube-Triple requires arranging three cubes into a goal configuration by pick-and-place.
In both environments, the required operations and their order vary with the start and goal states.
For each environment, we train all methods on 1,000 episodes from the OGBench play dataset and evaluate on 100 test episodes, using $256 \times 256$ RGB images from the front and side views as observations.
For \methodname{}, we define a symbolic domain with predicates such as Aligned, Holding, and Closed, and operators such as Approach, Lift, and Close.

% P2: Evaluation protocol
\subsubsection{Evaluation Protocol}
To evaluate planning across horizons, we sample start--goal pairs separated by 50, 100, or 150 actions within test episodes, excluding pairs whose start state already satisfies the goal.
We use 100 pairs per horizon for each of three sampling seeds (900 pairs per environment).
All methods are evaluated on the same pairs with a budget of 300 actions.
Success is determined from simulator states using the OGBench criteria, which correspond to satisfying the symbolic goal $G$ in the ground-truth state.

\subsubsection{Baselines}
We compare \methodname{} against two flat world model planners, JEPA-WM~\cite{terver2026jepawm} and LeWM~\cite{maes2026lewm}, and three hierarchical world model planners, HWM~\cite{zhang2026hwm}, H-JEPA~\cite{zhang2026hjepa}, and WorldDP~\cite{goswami2026worlddp}.
Since no official implementation of WorldDP is publicly available, we reimplement it following the original paper.
All methods that use a pretrained visual encoder share the same frozen DINOv3 encoder~\cite{simeoni2026dinov3}.

% P4: Implementation details
\subsubsection{Implementation Details}
For each environment, \methodname{} uses JEPA-WM as its frozen world model, and only the abstractor and concretizer are trained on the same play dataset.
The abstractor checks the symbolic state every five actions, and the concretizer regenerates the latent subgoal every 30 actions.

% ===================================================================== %

\begin{table}[t]
\newcommand{\ms}[2]{#1\,{\scriptsize$\pm$#2}}
\newcommand{\best}[2]{\textbf{#1}\,{\scriptsize$\pm$#2}}
\newcommand{\hd}[1]{\multicolumn{1}{c}{#1}}
\newcommand{\env}[1]{\multirow{6}{*}{\rotatebox[origin=c]{90}{\textbf{#1}}}}
\caption{
Success rates (\%) at task horizons of 50, 100, and 150 actions.
Mean $\pm$ std over three sampling seeds.
}
\label{tab:main_results}
\footnotesize
\setlength{\tabcolsep}{2pt}
\renewcommand{\arraystretch}{1.15}
\begin{tabular*}{\columnwidth}{@{\extracolsep{\fill}}c@{\hspace{4pt}}l rrr r@{}}
\toprule
& Method & \hd{50} & \hd{100} & \hd{150} & \hd{Overall} \\
\midrule
\env{Scene}
& HWM     & \ms{24.0}{2.6}   & \ms{18.7}{4.6}   & \ms{10.0}{2.0}   & \ms{17.6}{1.7}   \\
& H-JEPA  & \ms{28.0}{2.6}   & \ms{24.3}{6.5}   & \ms{12.3}{1.5}   & \ms{21.6}{3.3}   \\
& WorldDP & \ms{46.7}{7.0}   & \ms{39.0}{3.6}   & \ms{25.0}{2.6}   & \ms{36.9}{1.9}   \\
& LeWM    & \ms{46.7}{0.6}   & \ms{27.0}{4.6}   & \ms{14.7}{1.5}   & \ms{29.4}{2.1}   \\
& JEPA-WM & \ms{4.7}{2.1}    & \ms{5.0}{1.0}    & \ms{1.3}{0.6}    & \ms{3.7}{0.9}    \\
& \methodname{} (Ours)
          & \best{69.0}{4.0} & \best{57.7}{3.5} & \best{46.7}{2.5} & \best{57.8}{0.5} \\
\midrule
\env{Cube-Triple}
& HWM     & \ms{8.3}{4.2}    & \ms{3.7}{2.3}    & \ms{2.3}{0.6}    & \ms{4.8}{0.5}    \\
& H-JEPA  & \ms{6.3}{1.2}    & \ms{1.3}{1.5}    & \ms{1.0}{1.0}    & \ms{2.9}{1.0}    \\
& WorldDP & \ms{51.3}{8.5}   & \ms{26.3}{3.8}   & \ms{17.7}{4.5}   & \ms{31.8}{4.7}   \\
& LeWM    & \ms{21.3}{2.5}   & \ms{4.0}{1.7}    & \ms{4.3}{1.5}    & \ms{9.9}{0.8}    \\
& JEPA-WM & \ms{8.7}{3.1}    & \ms{0.7}{1.2}    & \ms{0.7}{0.6}    & \ms{3.3}{0.9}    \\
& \methodname{} (Ours)
          & \best{80.3}{4.0} & \best{66.3}{4.9} & \best{49.0}{2.6} & \best{65.2}{2.2} \\
\bottomrule
\end{tabular*}
\vspace{-10pt}
\end{table}

% ===================================================================== %

\subsection{Results and Analysis}

% Q1: Same world model
We first compare \methodname{} with JEPA-WM, which uses the same world model and planner without symbolic planning (Table~\ref{tab:main_results}).
\methodname{} raises the success rate from 3.7\% to 57.8\% in Scene and from 3.3\% to 65.2\% in Cube-Triple.
We observe that JEPA-WM tends to match the robot pose in the goal observation rather than the object states, which results in low success rates.
In contrast, \methodname{} plans toward a short-horizon latent subgoal that represents the outcome of the current operator.
These results show that symbolic planning enables a frozen world model to solve multi-stage tasks, supporting our hypothesis.

\begin{figure}[!t]
    \centering
    \includegraphics[width=\columnwidth]{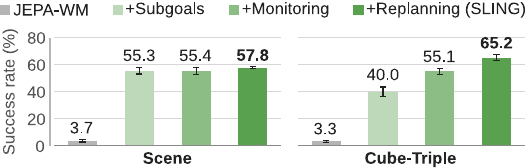}
    \vspace{-10pt}
    \caption{
    Overall success rates (\%) as the components of \methodname{} are added one at a time to JEPA-WM, which uses the same world model.
    Mean $\pm$ std over three sampling seeds.
    }
    \label{fig:ablation}
    \vspace{-10pt}
\end{figure}

% Q2: Components
Next, we check whether the symbolic state and goal estimated by the abstractor lead to valid task plans.
The initial task plan is valid with respect to the ground truth in 94.8\% of Scene pairs and 98.3\% of Cube-Triple pairs.
Starting from these initial task plans, we then add the components of \methodname{} to JEPA-WM one at a time (Fig.~\ref{fig:ablation}).
Adding latent subgoals combines task planning and concretization: each operator in the initial task plan is executed toward its latent subgoal for 30 actions before the next one starts.
Execution monitoring then moves to the next operator only after the effects of the current one are verified.
Symbolic replanning additionally recomputes the task plan from the updated symbolic state.
With latent subgoals alone, the success rate reaches 55.3\% in Scene and 40.0\% in Cube-Triple, accounting for most of the gain.
In Cube-Triple, execution monitoring adds 15.1 percentage points (pp) by verifying the completion of each operator, and symbolic replanning adds 10.1 pp by recovering from failures such as dropping a cube.
In Scene, however, they yield only a modest gain, as waiting for verification helps ensure completion but can also exhaust the action budget.

% Q3: Existing planners
Finally, \methodname{} outperforms the other flat and hierarchical world model planners at all task horizons in both environments (Table~\ref{tab:main_results}).
Its overall success rate exceeds that of WorldDP, the strongest baseline, by 20.9 pp in Scene and 33.4 pp in Cube-Triple.
We further analyze the 229 of the 900 Scene pairs in which an operation can succeed only after an operation on another object has been performed (e.g., pressing the button before opening the locked drawer).
On these pairs, \methodname{} achieves 38.0\%, more than twice the 16.6\% of WorldDP.
This highlights the benefit of considering preconditions and effects when the order of operations matters.

% ===================================================================== %
% ===================================================================== %

% ===================================================================== %

\section{Conclusion and Limitations}

% P1: Conclusion
In this work, we addressed multi-stage robotic manipulation tasks with latent world models.
Such tasks require both task planning to select and order operations and continuous action planning to execute each operation.
We developed \methodname{}, which integrates symbolic planning with a frozen latent world model through learned abstraction and concretization.
Experiments on OGBench Scene and Cube-Triple showed that this integration substantially improves the success rate of the frozen world model, which rarely solves the tasks on its own.
These results support our hypothesis that a frozen latent world model can solve multi-stage manipulation tasks by planning toward latent subgoals derived from a symbolic plan.

% P2: Limitations and future directions
Our framework assumes a predefined symbolic domain.
Learning predicates and operators directly from interaction data would make it easier to extend \methodname{} to new domains.
Moreover, a valid task plan does not guarantee success, since execution toward a latent subgoal can still fail.
As in bilevel planning~\cite{silver2022neurosymbolic}, the symbolic planner could switch to an alternative task plan when the world model predicts that a latent subgoal cannot be reached.
Finally, our current evaluation is limited to simulated benchmarks.
In future work, we plan to evaluate generalization to additional objects, such as extra cubes of unseen colors, and validate \methodname{} on real-robot tabletop manipulation under real-world observation noise and execution errors.

% ===================================================================== %

% \section*{Acknowledgments}

%% Use plainnat to work nicely with natbib. 

\bibliographystyle{plainnat}
\bibliography{references}

@inproceedings{ajith2026stripswm,
  author    = {Ajith, Abhiroop and Chamzas, Constantinos},
  title     = {{STRIPS-WM}: Learning grounded propositional {STRIPS}-style world models from images},
  booktitle = {Conference on Robot Learning (CoRL)},
  year      = {2026}
}

@misc{assran2025vjepa2,
  author       = {Assran, Mido and others},
  title        = {{V-JEPA} 2: Self-supervised video models enable understanding, prediction and planning},
  howpublished = {arXiv:2506.09985},
  year         = {2025}
}

@misc{barbeau2026lago,
  author       = {Barbeau, Samuel and Roy, Simon and Beltrame, Giovanni and Desrosiers, Christian and Thome, Nicolas},
  title        = {Latent goal prediction from language for model-based planning},
  howpublished = {arXiv:2606.20627},
  year         = {2026}
}

@inproceedings{carion2026sam3,
  author    = {Carion, Nicolas and others},
  title     = {{SAM} 3: {Segment Anything} with concepts},
  booktitle = {International Conference on Learning Representations (ICLR)},
  year      = {2026}
}

@article{fox2003pddl21,
  author  = {Fox, Maria and Long, Derek},
  title   = {{PDDL2.1}: An extension to {PDDL} for expressing temporal planning domains},
  journal = {Journal of Artificial Intelligence Research},
  volume  = {20},
  pages   = {61--124},
  year    = {2003}
}

@misc{goswami2026worlddp,
  author       = {Goswami, Raktim Gautam and Krishnamurthy, Prashanth and LeCun, Yann and Khorrami, Farshad},
  title        = {Unifying object-centric world models and diffusion policy: A hierarchical framework for multi-stage robotic tasks},
  howpublished = {arXiv:2606.08775},
  year         = {2026}
}

@misc{huang2026hwm,
  author       = {Huang, Jinbang and others},
  title        = {{H-WM}: Robotic task and motion planning guided by hierarchical world model},
  howpublished = {arXiv:2602.11291},
  year         = {2026}
}

@inproceedings{maes2026lewm,
  author    = {Maes, Lucas and {Le Lidec}, Quentin and Scieur, Damien and LeCun, Yann and Balestriero, Randall},
  title     = {{LeWorldModel}: Stable end-to-end joint-embedding predictive architecture from pixels},
  booktitle = {Advances in Neural Information Processing Systems (NeurIPS)},
  year      = {2026}
}

@inproceedings{park2025ogbench,
  author    = {Park, Seohong and Frans, Kevin and Eysenbach, Benjamin and Levine, Sergey},
  title     = {{OGBench}: Benchmarking offline goal-conditioned {RL}},
  booktitle = {International Conference on Learning Representations (ICLR)},
  year      = {2025}
}

@article{rubinstein1999cem,
  author  = {Rubinstein, Reuven},
  title   = {The cross-entropy method for combinatorial and continuous optimization},
  journal = {Methodology and Computing in Applied Probability},
  volume  = {1},
  number  = {2},
  pages   = {127--190},
  year    = {1999}
}

@inproceedings{silver2022neurosymbolic,
  author    = {Silver, Tom and Athalye, Ashay and Tenenbaum, Joshua B. and {Lozano-P{\'e}rez}, Tom{\'a}s and Kaelbling, Leslie Pack},
  title     = {Learning neuro-symbolic skills for bilevel planning},
  booktitle = {Conference on Robot Learning (CoRL)},
  pages     = {701--714},
  year      = {2022}
}

@article{simeoni2026dinov3,
  author  = {Sim{\'e}oni, Oriane and others},
  title   = {{DINOv3}},
  journal = {Transactions on Machine Learning Research},
  year    = {2026}
}

@article{terver2026jepawm,
  author  = {Terver, Basile and Yang, Tsung-Yen and Ponce, Jean and Bardes, Adrien and LeCun, Yann},
  title   = {What drives success in physical planning with joint-embedding predictive world models?},
  journal = {Transactions on Machine Learning Research},
  year    = {2026}
}

@misc{zhang2026hjepa,
  author       = {Zhang, Wancong and Terver, Basile and Rabbat, Michael and LeCun, Yann and Balestriero, Randall},
  title        = {{H-JEPA}: End-to-end learning of hierarchical world models for visual planning},
  howpublished = {arXiv:2610.06805},
  year         = {2026}
}

@inproceedings{zhang2026hwm,
  author    = {Zhang, Wancong and others},
  title     = {Hierarchical planning with latent world models},
  booktitle = {Conference on Robot Learning (CoRL)},
  year      = {2026}
}

@inproceedings{zhou2025dinowm,
  author    = {Zhou, Gaoyue and Pan, Hengkai and LeCun, Yann and Pinto, Lerrel},
  title     = {{DINO-WM}: World models on pre-trained visual features enable zero-shot planning},
  booktitle = {International Conference on Machine Learning (ICML)},
  pages     = {79115--79135},
  year      = {2025}
}

\end{document}